\documentclass[11pt,a4paper]{article}
\usepackage{depthcore}

\makeatletter
\providecommand{\@LN}[2]{}
\makeatother
\usepackage{multirow}
\usepackage{tabularx}
\usepackage{colortbl}
\usepackage{float}
\usepackage{placeins}
\usepackage[colorlinks,linkcolor=DCLink,citecolor=DCLink,urlcolor=DCLink]{hyperref}
\usepackage[capitalise,noabbrev]{cleveref}

\definecolor{rowhl}{rgb}{0.90,0.95,0.99}
\definecolor{rowhlsub}{rgb}{0.95,0.97,0.99}
\definecolor{tblhead}{rgb}{0.93,0.94,0.96}
\definecolor{muted}{rgb}{0.48,0.50,0.54}
\definecolor{rowgray}{rgb}{0.96,0.96,0.97}

\newcommand{\NarrowBreak}{}

\newcommand{\ours}{\textbf{SHaRe}\xspace}
\newcommand{\share}{SHaRe\xspace}

\newcommand{\R}{\mathbb{R}}
\newcommand{\SO}{\mathrm{SO}(3)}

\newcommand{\K}{\mathbf{K}}
\newcommand{\Tmat}{\mathbf{T}}

\setlist{nosep,leftmargin=*}
\DCLayout

\newcommand{\PaperShortTitle}{SHaRe}
\newcommand{\PaperSubtitle}{Stereo 3D Hand Reconstruction from~Egocentric~Videos~in~the~Wild}
\newcommand{\PaperTitle}{\PaperShortTitle: \PaperSubtitle}
\newcommand{\DCBrandMark}{\includegraphics[width=33mm]{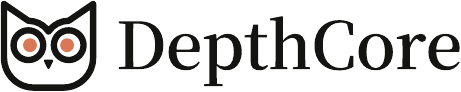}}
\begin{document}

\title{\PaperTitle}
\hypersetup{
  pdftitle={\PaperTitle},
  pdfauthor={Xinhai Chang, Ziyi Zhao, Yang Bai, Tianle Chen, Tianyi Yang, Yuehan Liu, Yuluyang Xie, Jiaheng Li, Wenzheng Chen}
}
\newcommand{\PaperAuthors}{%
  Xinhai Chang$^{1,2}$\quad Ziyi Zhao$^{1}$\quad Yang Bai$^{1}$\quad
  Tianle Chen$^{1,2}$\quad Tianyi Yang$^{1,2}$\\[2pt]
  Yuehan Liu$^{1}$\quad Yuluyang Xie$^{1}$\quad
  Jiaheng Li$^{1,2}$\quad Wenzheng Chen$^{1,2\dagger}$%
}
\newcommand{\PaperAffiliations}{$^{1}$Peking University\qquad $^{2}$DepthCore}
\newcommand{\PaperCorrespondence}{$^{\dagger}$Corresponding author}
\newcommand{\PaperURL}{\url{https://depthcore-intelligence.github.io/SHaRe/}}
\newcommand{\CodeURL}{\url{https://github.com/DepthCore-Intelligence/SHaRe}}
\author{%
  \PaperAuthors\\[4pt]
  {\normalsize \PaperAffiliations\qquad {\small \PaperCorrespondence}}\\[1pt]
  {\small \PaperURL}%
}

\begin{abstract}

Recovering metrically accurate 3D hand motion from egocentric video is essential for transferring human demonstrations to robot manipulation.
Monocular methods remain limited by depth--scale ambiguity across unseen cameras and gloved hands, whereas tightly coupled stereo trackers bind to specific disparity backbones and offer no monocular fallback.
In this work, we present \ours, a unified framework for online metric 3D hand reconstruction from stereo and monocular egocentric video.
Rather than fusing matcher-specific stereo features, \share interfaces through explicit metric depth maps combined with full-frame visual context and uncertainty-gated wrist fusion, enabling zero-retrain swaps across stereo depth estimators.
Because stereo cameras observe the outer hand surface rather than interior skeletal joints, a dual-eye surface refiner iteratively projects 3D joints and MANO mesh vertices into both views to align binocular appearance and surface depth cues, supporting dense stereo, depth-free sparse stereo, and monocular inference within the same architecture.
Finally, a frozen-backbone causal temporal refiner suppresses 3D jitter online without future frames or single-frame drift.
Across five calibrated stereo benchmarks and zero-shot EHLE, stereo \share achieves \textbf{13.51\,mm} mean absolute 3D joint error (\textbf{52.1\%} lower than StereoHand) and \textbf{91.28\%} AP$_{50}$ at \textbf{38.3\,FPS} throughput.
Using the same weights with a single camera, \share reaches \textbf{20.70\,mm} at \textbf{141.6\,FPS}, still outperforming StereoHand with full stereo input (28.23\,mm), while a depth-free sparse-stereo variant retains 91.4\% of the stereo gain (\textbf{14.13\,mm}) at \textbf{134.4\,FPS}.

\end{abstract}

\begin{teaserfigure}
  \centering
  \gdef\DCFigureImage{\includegraphics[width=.95\linewidth,height=\DCFigureHeight,keepaspectratio]{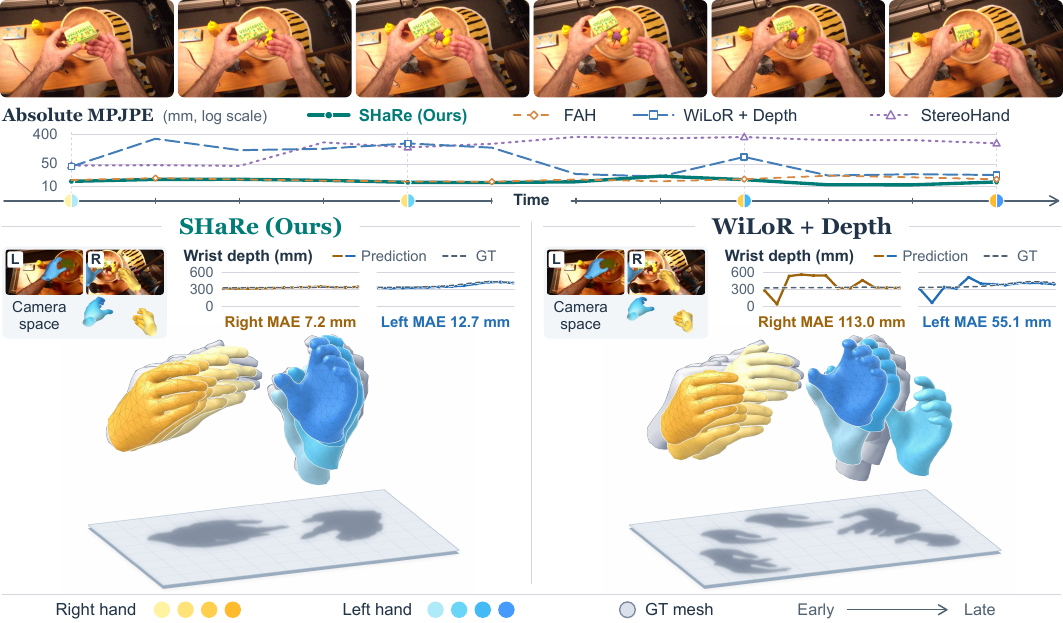}}
  \caption{
  \textbf{Metrically accurate 3D hand reconstruction from egocentric video.}
  Visually plausible hand overlays in 2D can hide large absolute 3D depth errors.
  \textbf{Top:} Input frames and per-frame absolute MPJPE (log scale).
  \textbf{Bottom:} Stereo overlays, wrist-depth trajectories against ground truth (dashed), and 3D hand meshes (light to dark from early to late; ground truth in gray) comparing \share against WiLoR lifted with stereo depth.
  While naive depth lifting still drifts by 113.0 and 55.1\,mm in wrist depth, \share tracks both hands within 7.2 and 12.7\,mm MAE.
  }
  \label{fig:teaser}
\end{teaserfigure}

\section{Introduction}
\label{sec:intro}

Egocentric human videos offer a scalable source of supervision for robot manipulation~\cite{kareer2025egomimic,luo2025beingh0,yang2025egovla,zheng2026egoscale}.
Transferring human demonstrations to robots requires accurate 3D hand motion at metric scale, capturing both global wrist trajectories and fine-grained finger articulation so physical quantities such as reaching distances and grasp widths are preserved.

Recent methods have steadily improved 3D hand reconstruction from monocular video.
Single-image estimators such as HaMeR~\cite{pavlakos2024hamer}, WiLoR~\cite{potamias2025wilor}, and FAH~\cite{fah2026} recover detailed hand pose from cropped regions, while video approaches~\cite{wang2026vidihand,liu2026aceegohand,wang2026vidihand2} exploit temporal context to handle occlusion and truncation.
Yet monocular projection inherently couples hand scale with depth: even visually plausible 2D overlays often hide centimeter-scale 3D drift (\cref{fig:teaser}), especially under novel cameras or protective gloves, and clip-level video diffusion targets offline processing rather than online streaming.
Calibrated stereo cameras on egocentric headsets resolve metric scale through triangulation.
StereoHand~\cite{ren2026stereohand} incorporates stereo matching features for metric localization, but binding hand decoding directly to matcher-specific features prevents drop-in upgrades to stronger depth estimators, increases sensitivity across camera rigs, and leaves no monocular fallback when stereo depth is unavailable.

Exploiting stereo geometry also confronts a physical mismatch: stereo cameras observe the outer skin or glove surface, whereas hand pose is defined by interior skeletal joints.
This surface-to-skeleton offset varies with hand morphology, articulation, and glove thickness.
Simply lifting a monocular prediction with calibrated stereo wrist depth therefore fails to solve metric 3D reconstruction: it can even degrade full-hand accuracy (\cref{fig:teaser}), and even oracle ground-truth wrist depth leaves substantial error because orientation and finger articulation remain ungrounded.

\begin{figure*}[t]
\centering
\includegraphics[width=\linewidth]{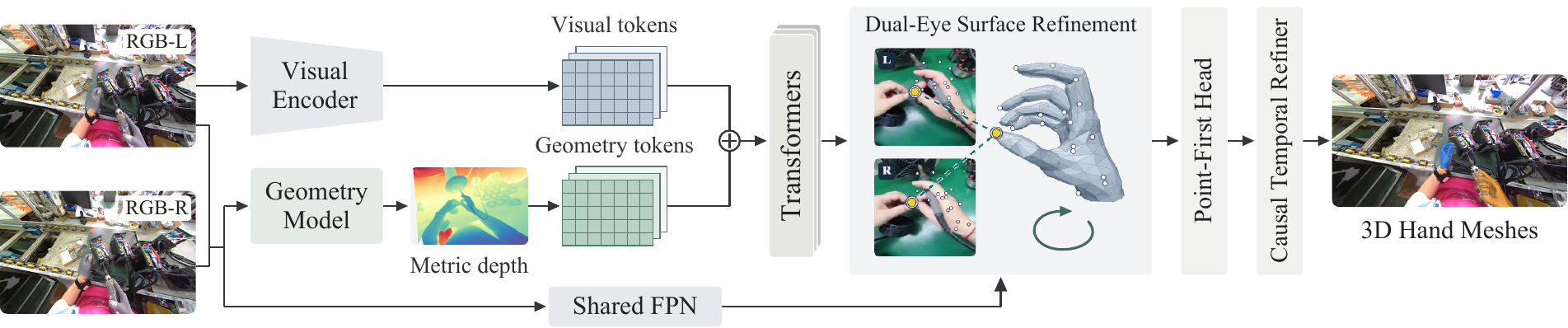}
\caption{\textbf{Overview of \share.}
A full-frame visual encoder and an optional, interchangeable geometry model encode appearance and explicit metric depth for a Transformer decoder that predicts initial MANO hands via uncertainty-gated wrist fusion.
Dual-eye surface refinement then iteratively projects 3D joints and mesh vertices into shared-FPN binocular features and metric depth to refine position and articulation, followed by a Point-First Head and a Causal Temporal Refiner for temporally consistent 3D hand meshes.}
\label{fig:pipeline}
\end{figure*}

In this work, we present \ours, a unified framework for online metric 3D hand reconstruction from stereo and monocular egocentric video (\cref{fig:pipeline}).
Our core design decouples hand reconstruction from specific stereo matchers through an explicit metric depth interface (\cref{sec:global_recon}).
We triangulate disparities from a frozen stereo matcher into metric depth and encode them alongside full-frame RGB features that preserve forearm context for distinguishing the wearer's hands from bystanders.
A Transformer decoder predicts coarse MANO~\cite{romero2017mano} hands together with a learned surface-to-wrist offset, adaptively fusing geometry-based wrist depth with a monocular prior via learned uncertainties.

To recover accurate finger articulation without cropping away full-frame context, we introduce a dual-eye surface refiner (\cref{sec:surface_refiner}).
Starting from the coarse hand, it projects 21 skeletal joints and 64 MANO surface vertices into both camera views, gathering high-resolution binocular features and signed depth residuals to iteratively refine position, orientation, and articulation.
Because every cue passes through calibrated projection, the same architecture supports three operating modes: dense stereo depth, a depth-free sparse-stereo mode using binocular projection alone, and monocular inference with the dense checkpoint trained under random view dropout.

For video streams, we decouple spatial perception from temporal filtering (\cref{sec:temporal_refiner}).
With the spatial network frozen, a compact causal temporal refiner updates wrist translation and $\SO$ joint rotations using past motion and predicted hand uncertainty, suppressing jitter online while preserving exact single-frame predictions when temporal context is unavailable.

In summary, our main contributions are:
\begin{itemize}
    \item \textbf{Decoupled metric stereo--monocular reconstruction.}
    We interface hand reconstruction through explicit metric depth and uncertainty-gated wrist fusion rather than matcher-specific disparity features, unifying stereo and monocular inference in one checkpoint and enabling zero-retrain swaps across stereo estimators (\cref{sec:global_recon}).

    \item \textbf{Dual-eye surface refinement across geometry budgets.}
    Projecting both skeletal joints and MANO skin vertices into binocular features and metric depth jointly resolves wrist placement and finger articulation, while supporting a fast depth-free sparse-stereo mode (\cref{sec:surface_refiner}).

    \item \textbf{Low-lag causal temporal refinement and strong empirical gains.}
    A compact causal temporal refiner cuts 3D jitter by 24.4\% and reduces fingertip velocity error without reversal error degradation (\cref{sec:temporal_refiner}). Across five stereo benchmarks, \ours reaches 13.51\,mm mean absolute 3D error (52.1\% below StereoHand~\cite{ren2026stereohand}), beats StereoHand's stereo accuracy on average even with monocular input (20.70 vs.\ 28.23\,mm), retains 91.4\% of the stereo gain at 134.4\,FPS in sparse-stereo mode, and attains 91.28\% zero-shot AP$_{50}$ on EHLE~\cite{ropedia2026ehle}.
\end{itemize}

\section{Related Work}
\label{sec:related}

\noindent\textbf{3D Hand Reconstruction.}
Monocular methods typically detect hands and regress MANO~\cite{romero2017mano} parameters from image crops~\cite{moon2023interwild,pavlakos2024hamer,dong2024hamba,prakash2024wildhands,potamias2025wilor} or predict 2D/3D keypoints and surface points before parametric fitting~\cite{fah2026}, recovering absolute position through camera geometry or 2D--3D alignment~\cite{valassakis2024handdgp}.
Video approaches introduce temporal models, motion priors, or world-space camera tracking~\cite{yu2025dynhamr,zhang2025hawor,lin2026omnihands,zhu2026mint,ren2026infinihand}, and video diffusion methods reconstruct occluded hands directly on full frames~\cite{wang2026vidihand,liu2026aceegohand,wang2026vidihand2}.
Even with strong 2D alignment, monocular depth stays bounded by hand-size and glove priors, and clip-level diffusion targets offline annotation rather than online control.
Multi-view trackers resolve metric scale geometrically: UmeTrack~\cite{han2022umetrack} tracks hands from synchronized headset views, POEM~\cite{yang2023poem,yang2025poemv2} aggregates calibrated multi-view cues via point-embedded transformers, StereoHand~\cite{ren2026stereohand} couples disparity-aligned stereo features with cropped hand estimation and stereo SLAM, and MiroHand~\cite{wu2026mirohand} models RGB, camera geometry, and optional depth in one model.
Rather than binding to matcher-specific features or cropping out forearm context, \share focuses on online metric reconstruction in camera coordinates through an explicit depth interface on full frames, supporting interchangeable matchers and monocular fallback.

\noindent\textbf{Metric Depth Estimation.}
Zero-shot stereo matchers such as StereoViT~\cite{zhang2026stereovit}, Fast-Foun\-da\-tion\-Ste\-reo~\cite{wen2025fastfoundationstereo}, and S$^2$M$^2$~\cite{min2025s2m2} generalize cleanly across calibrated camera rigs, while monocular models such as Metric3D~\cite{yin2023metric3d} and Depth Pro 2~\cite{hu2026depthpro2} predict metric depth from a single view.
Using metric depth maps as an explicit boundary lets \share adopt stronger stereo estimators without retraining while avoiding the scale drift of monocular depth predictors.

\noindent\textbf{Pose Refinement and Online Filtering.}
WiLoR~\cite{potamias2025wilor} refines hand meshes by projecting vertices onto single-view feature maps, and POEM~\cite{yang2023poem,yang2025poemv2} fuses multi-view features through 3D basis points.
\share projects 21 skeletal joints and 64 MANO surface vertices into dual-eye features and metric depth, combining epipolar appearance with signed depth residuals.
For online temporal filtering, classical causal filters (EMA, One Euro~\cite{casiez2012oneeuro}, and constant-velocity Kalman~\cite{kalman1960filter}) trade smoothness against lag or reversal overshoot; our causal temporal refiner learns uncertainty-conditioned pose-space updates that markedly improve this trade-off with zero single-frame drift.

\section{Method}
\label{sec:method}

\subsection{Overview}
\label{sec:method_overview}

Given calibrated stereo frames $(I_L, I_R)$ with intrinsics $(\K_L, \K_R)$ and right-to-left extrinsics $\Tmat_{R\to L}$ (or a monocular stream $(I_L, \K_L)$), \share predicts the presence of both wearer hands and recovers their MANO~\cite{romero2017mano} parameters: wrist translation $\mathbf{t}\in\R^3$, global orientation $\mathbf{R}\in\SO$, finger articulation $\boldsymbol{\theta}\in\SO^{15}$, and shape $\boldsymbol{\beta}\in\R^{10}$, yielding 778 mesh vertices $\mathbf{V}$ and 21 joints $\mathbf{J}$ in the left camera frame.
As illustrated in \cref{fig:pipeline}, \share follows a three-stage design: global decoding from full-frame appearance and an explicit metric stereo interface (\cref{sec:global_recon}), dual-eye surface refinement with a Point-First Head (\cref{sec:surface_refiner}), and frozen-backbone causal temporal refinement in pose space (\cref{sec:temporal_refiner}).

\subsection{Metric Interface and Global Reconstruction}
\label{sec:global_recon}

\noindent\textbf{Explicit Metric Stereo Interface.}
Passing raw disparity features directly into a hand decoder entangles 3D scale with training camera baselines and locks the network to a single matcher.
When dense depth is active, we instead invoke a frozen stereo matcher on rectified stereo pairs and triangulate estimated disparity $d(u,v)$ into metric depth using focal length $f_{x,L}$, principal-point offsets $(c_{x,L}, c_{x,R})$, baseline $B = \|\mathbf{p}_{R\to L}\|_2$ (the translation norm of $\Tmat_{R\to L}$), and a small floor $\epsilon > 0$ (\cref{eq:triangulation}):
\begin{equation}
Z(u,v) = \frac{f_{x,L}\, B}{\max\!\big(d(u,v) + (c_{x,R} - c_{x,L}),\; \epsilon\big)},
\label{eq:triangulation}
\end{equation}
adapting directly across different camera intrinsics and baselines and allowing stronger stereo matchers to be swapped in without retraining.
Warping $I_R$ onto $I_L$ yields photometric consistency $c_{\mathrm{warp}}$, while a validity mask $m_{\mathrm{valid}}$ filters out invalid disparities, out-of-bounds correspondences, and out-of-range depths.
We form a nine-channel geometric tensor $\mathbf{G}$ from $\log Z$, scaled inverse depth $1/Z$, back-projected $(X,Y,Z)$, bounded log-depth gradients $(\tilde{\nabla}_x,\tilde{\nabla}_y)$, $c_{\mathrm{warp}}$, and $m_{\mathrm{valid}}$, and encode it with a stride-16 CNN into geometric tokens $\mathbf{F}_{\mathrm{geo}}$.

\noindent\textbf{Full-Frame Visual Context.}
In parallel, a DINOv3-L~\cite{simeoni2026dinov3} backbone extracts multi-layer tokens fused at $1/16$ resolution ($\mathbf{F}_{\mathrm{vis}}$) from the full left frame.
Keeping the full image preserves forearm and body context needed to separate the wearer's hands from bystanders.
A separate shared-weight CNN feature pyramid (FPN) also extracts $1/4$-resolution local features $(\mathbf{F}_L, \mathbf{F}_R)$ from both views at minimal overhead for surface refinement.
We combine visual and geometric tokens with camera ray embeddings $\mathbf{E}_{\mathrm{ray}}$ to form the global memory in \cref{eq:feature_fusion}:
\begin{equation}
\mathbf{M} =
\mathrm{LN}\!\left(
\mathbf{F}_{\mathrm{vis}} +
\mathbf{F}_{\mathrm{geo}} +
\mathbf{e}_{\mathrm{mode}}
\right) + \mathbf{E}_{\mathrm{ray}},
\label{eq:feature_fusion}
\end{equation}
where $\mathbf{e}_{\mathrm{mode}}$ marks depth availability and $\mathrm{LN}$ is layer normalization.
When dense depth is absent (for RGB-only monocular inputs or our sparse-stereo mode), a learned depth-mask token replaces $\mathbf{F}_{\mathrm{geo}}$ while calibrated camera rays remain intact.

\noindent\textbf{Global Hand Decoding and Uncertainty-Gated Fusion.}
A six-layer Transformer decoder updates one hand query and 21 joint queries per hand against $\mathbf{M}$ to predict hand presence, shape, global orientation, and 15 finger rotations in continuous 6D form~\cite{zhou2019continuity}.
To place the wrist in metric 3D space, we regress 2D wrist coordinates $(u_w,v_w)$ and combine two depth estimates: an intrinsic-scaled monocular prior $z_{\mathrm{mono}}$ and a geometry-based estimate $z_{\mathrm{geo}} = z_{\mathrm{surf}} + \delta_z$.
Because stereo depth often bleeds into the background around thin wrists, we compute $z_{\mathrm{surf}}$ from valid depths in a local window around $(u_w,v_w)$, using the median on smooth surfaces and switching to a foreground lower percentile whenever high local dispersion signals a depth discontinuity; this rejects background bleed without a hand segmentation mask.
A learned offset $\delta_z$ then bridges the outer skin or glove surface to the interior wrist joint.

Because the relative reliability of $z_{\mathrm{geo}}$ and $z_{\mathrm{mono}}$ changes under occlusion, textureless gloves, or missing depth, a confidence head predicts heteroscedastic uncertainties $(\sigma_{\mathrm{mono}}, \sigma_{\mathrm{geo}})$ from wrist features, local depth statistics, and the discrepancy $|z_{\mathrm{geo}} - z_{\mathrm{mono}}|$, fusing the two estimates in \cref{eq:depth_fusion}:
\begin{equation}
\begin{aligned}
    w_{\mathrm{geo}} &=
    m_w \frac{\sigma_{\mathrm{mono}}^2}
    {\sigma_{\mathrm{geo}}^2 + \sigma_{\mathrm{mono}}^2}, \\
    z_w &= w_{\mathrm{geo}}z_{\mathrm{geo}}
    + (1-w_{\mathrm{geo}})z_{\mathrm{mono}},
\end{aligned}
\label{eq:depth_fusion}
\end{equation}
where $m_w\in\{0,1\}$ indicates valid surface depth.
We stop gradients through $w_{\mathrm{geo}}$ during training so 3D supervision trains $(z_{\mathrm{geo}}, z_{\mathrm{mono}})$ directly while heteroscedastic Laplace NLL~\cite{kendall2017uncertainties} calibrates the uncertainties.
Without valid depth, \cref{eq:depth_fusion} reduces to $z_{\mathrm{mono}}$.
Back-projecting $\mathbf{t}^{(0)} = z_w\K_L^{-1}[u_w,v_w,1]^\top$ initializes the coarse hand $(\mathbf{J}^{(0)}, \mathbf{V}^{(0)})$.

\subsection{Dual-Eye Surface Refinement}
\label{sec:surface_refiner}

Coarse $1/16$-scale tokens cannot resolve fine fingertip alignment, yet cropping around the hand discards the forearm context needed to reject bystanders.
Starting from $(\mathbf{J}^{(0)}, \mathbf{V}^{(0)})$, we sample $P{=}85$ 3D anchors per hand: all 21 skeletal joints plus 64 template MANO skin vertices chosen by farthest-point sampling.
Sampling surface vertices alongside interior joints directly aligns the mesh with stereo depth, since stereo cameras observe outer skin or gloves rather than internal bones.
At each iteration, every anchor $\mathbf{p}_i\in\R^3$ is projected into the available views to sample $1/4$-scale features and signed depth residuals (\cref{eq:surface_sampling}):
\begin{equation}
\begin{aligned}
    \mathbf{f}_{i,c} &= \mathbf{F}_c(\pi_c(\mathbf{p}_i)),
    \quad c\in\{L,R\}, \\
    \Delta z_i &= Z(\pi_L(\mathbf{p}_i))-[\mathbf{p}_i]_z,
\end{aligned}
\label{eq:surface_sampling}
\end{equation}
where $\pi_c$ projects into view $c$ ($\K_L$ for $L$; $\K_R, \Tmat_{R\to L}^{-1}$ for $R$) and $[\mathbf{p}_i]_z$ is the anchor depth.
Appearance features use bilinear interpolation and depth uses validity-aware downsampling and interpolation, with unavailable cues zero-filled.
Each point descriptor combines left and right features, cross-view differences $\mathbf{f}_{i,L}-\mathbf{f}_{i,R}$, cosine similarity, signed depth residuals $\Delta z_i$, visibilities, and wrist-relative 3D coordinates.
This single interface naturally supports three operating regimes: dense stereo (binocular features plus $\Delta z_i$), a separately trained sparse-stereo variant (zeroing $\Delta z_i$ while keeping calibrated epipolar cues across both views), and RGB-only monocular inference (zeroing both $\Delta z_i$ and right-view cues).

A shared MLP encodes these descriptors into 85 point tokens.
Each joint query receives a residual update from its matching point token, and all hand and joint queries attend to the 85 point tokens via cross-attention across two refinement iterations to update finger articulation $\boldsymbol{\theta}$, shape $\boldsymbol{\beta}$, and pose features.
From the refined features, a Point-First Head then predicts auxiliary wrist-relative 3D joints and per-joint Laplace uncertainties alongside final $\SO$ global orientation and bounded translation residuals for the MANO hand, passing aggregated hand uncertainty to temporal refinement.

\subsection{Causal Temporal Refiner}
\label{sec:temporal_refiner}

Coupling heavy temporal transformers into the spatial backbone serializes video frames and risks drifting on static or low-rate inputs.
Instead, we freeze all spatial weights and apply a 0.14M-parameter two-layer MLP directly in MANO pose space.
Conditioned on motion history, frame gap $\Delta t$, and aggregated hand uncertainty from the Point-First Head, the refiner predicts bounded gains $(\alpha_{\mathrm{pos}}, \alpha_{\mathrm{cv}}, \alpha_r, \{\alpha_{k}\}_{k=1}^{15})$ that update translation and $\SO$ rotations causally (\cref{eq:smoother}):
\begin{equation}
\begin{aligned}
\mathbf{t}_t^{\mathrm{out}} &= \mathbf{t}_t + \alpha_{\mathrm{pos}} \Delta\mathbf{t}_{\mathrm{prev}} + \alpha_{\mathrm{cv}}(\Delta\mathbf{t}_{\mathrm{cv}} - \Delta\mathbf{t}_{\mathrm{prev}}), \\
\mathbf{R}_t^{\mathrm{out}} &= \mathbf{R}_t\,\mathcal{R}(\mathbf{e}_6 + \alpha_r \Delta\mathbf{r}_{\mathrm{glob}}), \\
\boldsymbol{\theta}_{k,t}^{\mathrm{out}} &= \boldsymbol{\theta}_{k,t}\,\mathcal{R}(\mathbf{e}_6 + \alpha_k \Delta\mathbf{r}_k),
\end{aligned}
\label{eq:smoother}
\end{equation}
where $\Delta\mathbf{t}_{\mathrm{prev}} = \mathbf{t}_{t-1}^{\mathrm{out}} - \mathbf{t}_t$ and $\Delta\mathbf{t}_{\mathrm{cv}} = \hat{\mathbf{t}}_t^{\mathrm{cv}} - \mathbf{t}_t$ with constant-velocity forecast $\hat{\mathbf{t}}_t^{\mathrm{cv}} = \mathbf{t}_{t-1}^{\mathrm{out}} + \mathbf{v}_{t-1}\Delta t$, $\Delta\mathbf{r}_{\mathrm{glob}} = \operatorname{rot6d}(\mathbf{R}_t^\top\mathbf{R}_{t-1}^{\mathrm{out}}) - \mathbf{e}_6$ (and analogously for $\Delta\mathbf{r}_k$) are relative 6D rotation residuals from the previous refined pose, $\mathbf{e}_6$ is the 6D identity, and $\mathcal{R}(\cdot)$ maps 6D vectors to $\SO$.
Refinement activates only when the hand was detected in the previous frame with $0 < \Delta t \le 80$\,ms.
Because the spatial backbone stays stateless, batched inference across $B$ clips of length $T$ runs $B{\cdot}T$ frames in parallel and loops only the 0.14M MLP over time, preserving throughput with strictly zero single-frame drift.

\subsection{Training}
\label{sec:training}

We train \share in two stages after filtering multi-dataset training annotations for anatomical chirality, bone-length bounds, and depth validity.
In Stage~1, we jointly train the visual and geometric encoders, global decoder, dual-eye surface refiner, and Point-First Head on single frames with the stereo matcher frozen, applying random view dropout so one checkpoint handles stereo and monocular inputs (\cref{eq:loss_s1}):
\begin{equation}
\begin{aligned}
\mathcal{L}_{\mathrm{S1}} &= \lambda_{\mathrm{3D}}\mathcal{L}_{\mathrm{3D}} + \lambda_{\mathrm{2D}}\mathcal{L}_{\mathrm{2D}} + \lambda_{\mathrm{M}}\mathcal{L}_{\mathrm{MANO}}
\NarrowBreak + \lambda_{z}\mathcal{L}_{\mathrm{depth}} + \lambda_{\mathrm{u}}\mathcal{L}_{\mathrm{NLL}} + \lambda_{p}\mathcal{L}_{\mathrm{pres}},
\end{aligned}
\label{eq:loss_s1}
\end{equation}
combining absolute and wrist-relative 3D joint loss, 2D reprojection, MANO mesh and rotation supervision where available, wrist depth supervision, heteroscedastic Laplace NLL for wrist and per-joint uncertainties, and hand presence.
In Stage~2, we freeze all spatial weights and train only the Causal Temporal Refiner on 16-frame clips using per-frame reconstruction fidelity alongside ground-truth velocity, acceleration, and third-difference matching together with an excess-acceleration penalty.

\begin{table*}[t]
  \providecommand{\BenchmarkWidth}{.87\linewidth}
  \centering\captionsetup{width=\BenchmarkWidth}
  \caption{\textbf{Hand detection and 3D reconstruction.}
    We score hands with at least three annotated joints projecting inside the left image on SHOW3D (448 clips) and HOT3D (Quest~3, held-out P0017, 25 clips, evaluated on the shared 20 valid annotated joints excluding the unannotated thumb CMC).
    F1 measures detection (\%). Abs, MPJPE, and PA give matched-hand joint errors (mm) in camera, wrist-relative, and Procrustes-aligned coordinates, while Abs-p places all joints of a missed hand at $(0,0,500)$\,mm. \share{} uses the same weights for both inputs. Bold and underline indicate first and second place.}
  \label{tab:main_full7}
  \fontsize{8.1pt}{9.5pt}\selectfont
  \setlength{\tabcolsep}{2pt}
  \renewcommand{\arraystretch}{1.02}
  \setlength{\aboverulesep}{0.28ex}
  \setlength{\belowrulesep}{0.33ex}
  \begin{tabular*}{\BenchmarkWidth}{@{\extracolsep{\fill}}llcccccccccc@{}}
    \toprule
    \multirow{2}{*}{\textbf{Method}} & \multirow{2}{*}{\textbf{Input}} &
    \multicolumn{5}{c}{\textbf{SHOW3D}} & \multicolumn{5}{c@{}}{\textbf{HOT3D}} \\
    \cmidrule(lr){3-7}\cmidrule(l){8-12}
    & & F1\,$\uparrow$ & Abs\,$\downarrow$ & Abs-p\,$\downarrow$ & MPJPE\,$\downarrow$ & PA\,$\downarrow$ & F1\,$\uparrow$ & Abs\,$\downarrow$ & Abs-p\,$\downarrow$ & MPJPE\,$\downarrow$ & PA\,$\downarrow$ \\
    \midrule
    WiLoR & Mono & 93.34 & 39.55 & 64.39 & 32.55 & 7.63 & 96.12 & 51.50 & 62.65 & 60.57 & 9.70 \\
    FAH & Mono & 95.90 & 23.26 & 36.67 & 16.06 & 6.80 & \textbf{97.02} & 23.17 & 27.59 & 21.46 & \underline{8.66} \\
    MiroHand 1.0 & Mono & 91.56 & 31.96 & 67.23 & 18.97 & 7.88 & 88.83 & 28.88 & 84.53 & 31.38 & 10.38 \\
    ViDiHand2 & Mono & 95.58 & 39.00 & 46.40 & 24.28 & 9.10 & 94.81 & 36.85 & 36.91 & 29.18 & 10.22 \\
    StereoHand & Stereo & 97.87 & 29.97 & 31.93 & 23.56 & 9.75 & 96.04 & 28.63 & 29.16 & 32.42 & 11.09 \\
    \midrule
    \multirow{2}{*}{\ours{} (Ours)} & Mono & \underline{98.44} & \underline{19.07} & \underline{20.62} & \underline{13.09} & \underline{5.72} & \underline{96.50} & \underline{19.94} & \underline{20.91} & \underline{19.82} & 8.67 \\
     & Stereo & \textbf{98.45} & \textbf{11.05} & \textbf{12.66} & \textbf{11.35} & \textbf{5.55} & 96.46 & \textbf{12.52} & \textbf{13.35} & \textbf{18.76} & \textbf{8.51} \\
    \bottomrule
  \end{tabular*}
\end{table*}

\Needspace{8\baselineskip}
\section{Experiments}
\label{sec:exp}

\subsection{Experimental Setup}
\label{sec:setup}

\noindent\textbf{Datasets.}
We train and evaluate \share on five calibrated egocentric stereo benchmarks covering diverse cameras, scenes, and bare or gloved hands: SHOW3D~\cite{show3d2026}, HOT3D~\cite{banerjee2025hot3d}, EgoDemo Pro, EgoDemo Std~\cite{lightwheel2026egosuite}, and Human-1M~\cite{nvidia2026human1m} (evaluated on its held-out gloved split, Human-1M Glove), with non-overlapping training and test splits.
Continuous sequences from SHOW3D, HOT3D, and Human-1M Glove are used for temporal evaluation.
We additionally evaluate zero-shot in-the-wild localization on EHLE~\cite{ropedia2026ehle}, which is unseen during training.

\noindent\textbf{Baselines.}
We compare against five recent methods spanning single-frame monocular, video-based monocular, and stereo reconstruction: WiLoR~\cite{potamias2025wilor}, FAH~\cite{fah2026}, MiroHand~1.0~\cite{wu2026mirohand}, ViDiHand2~\cite{wang2026vidihand2}, and StereoHand~\cite{ren2026stereohand}, using their official checkpoints under a unified evaluation protocol.

\noindent\textbf{Metrics.}
Adapting the protocol of ViDiHand2~\cite{wang2026vidihand2}, we score all ground-truth hands with at least three annotated joints projecting inside the left image.
We report detection F1 (\%), matched-hand joint errors in millimeters (camera-space Abs-MPJPE denoted Abs, wrist-depth Root-Z, wrist-relative MPJPE, and Procrustes-aligned PA), and missed-hand penalized Abs-p (placing each missed hand at 0.5\,m depth).
On EHLE, we report wearer AP$_{50}$ (\%).
For temporal refinement and efficiency, we report relative reductions in jitter and fingertip velocity error, motion-conditioned Abs changes ($\Delta$Abs), motion lag (ms), inference speed, and peak GPU memory.

\noindent\textbf{Implementation.}
Input images are rectified and resized to $384\times512$.
We pair DINOv3-L~\cite{simeoni2026dinov3} with an optional, interchangeable geometry source, using frozen StereoViT~\cite{zhang2026stereovit} as the default dense depth estimator in our experiments or omitting dense depth in our sparse-stereo variant.
Following \cref{sec:training}, we train the spatial network with random view dropout and freeze it to train the causal temporal refiner on 16-frame clips using eight NVIDIA RTX PRO 5000 GPUs; main results evaluate the full two-stage model (reverting cleanly to Stage~1 on non-sequential frames).
Inference code, pretrained checkpoints, and evaluation scripts are publicly available.

\begin{table*}[t]
  \providecommand{\BenchmarkWidth}{.87\linewidth}
  \centering\captionsetup{width=\BenchmarkWidth}
  \caption{\textbf{Cross-dataset reconstruction and localization.}
    The mean weights all five 3D sets equally.
    We evaluate all methods on 3,600 EHLE clips using a unified 21-joint bounding-box conversion (15\% per-side expansion) and the official wearer AP$_{50}$ scorer.}
  \label{tab:additional_benchmarks}\label{tab:ehle3600}
  \fontsize{8.1pt}{9.5pt}\selectfont
  \setlength{\tabcolsep}{2pt}
  \renewcommand{\arraystretch}{1.02}
  \setlength{\aboverulesep}{0.28ex}
  \setlength{\belowrulesep}{0.33ex}
  \begin{tabular*}{\BenchmarkWidth}{@{\extracolsep{\fill}}llccccccc@{}}
    \toprule
    \multirow{2}{*}{\textbf{Method}} & \multirow{2}{*}{\textbf{Input}} &
    \multicolumn{6}{c}{\textbf{Abs-MPJPE (mm)} $\downarrow$} & \textbf{AP$_{50}$ (\%)} $\uparrow$ \\
    \cmidrule(lr){3-8}\cmidrule(l){9-9}
    & & SHOW3D & HOT3D & EgoDemo Pro & EgoDemo Std & Human-1M Glove & \textbf{Mean} & EHLE \\
    \midrule
    WiLoR & Mono & 39.55 & 51.50 & 89.84 & 49.38 & 64.19 & 58.89 & 80.46 \\
    FAH & Mono & 23.26 & 23.17 & 25.33 & 35.00 & 39.06 & 29.16 & 80.69 \\
    MiroHand 1.0 & Mono & 31.96 & 28.88 & 19.70 & 25.25 & 43.83 & 29.92 & 83.71 \\
    ViDiHand2 & Mono & 39.00 & 36.85 & 19.92 & 24.36 & 72.82 & 38.59 & 84.33 \\
    StereoHand & Stereo & 29.97 & 28.63 & 21.83 & \underline{16.12} & 44.62 & 28.23 & 83.22 \\
    \midrule
    \multirow{2}{*}{\ours{} (Ours)} & Mono & \underline{19.07} & \underline{19.94} & \underline{14.04} & 25.62 & \underline{24.84} & \underline{20.70} & \textbf{91.30} \\
     & Stereo & \textbf{11.05} & \textbf{12.52} & \textbf{11.94} & \textbf{13.86} & \textbf{18.17} & \textbf{13.51} & \underline{91.28} \\
    \bottomrule
  \end{tabular*}
\end{table*}

\subsection{Comparison with Existing Methods}
\label{sec:main_results}

\begin{figure*}[t]
\centering
\includegraphics[width=\linewidth]{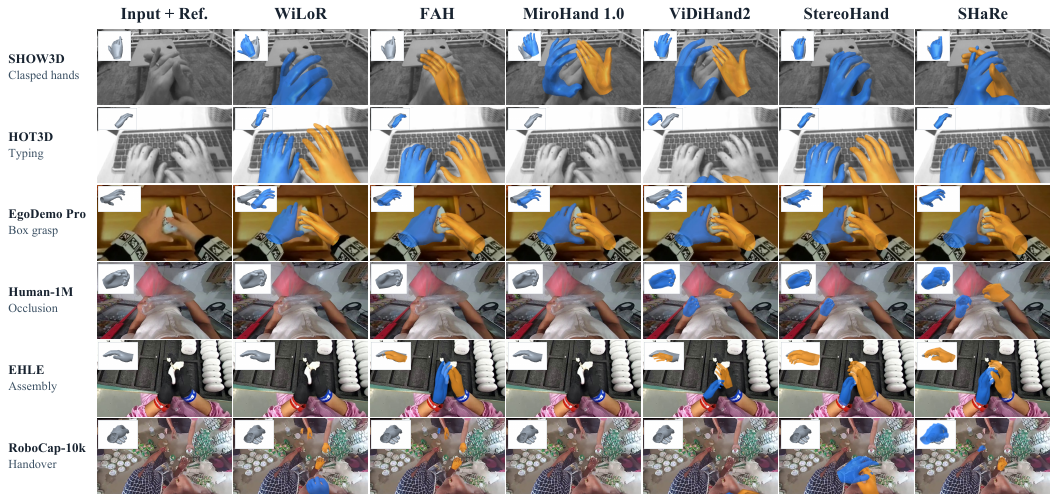}
\caption{
\textbf{Qualitative comparison across six egocentric scenes.}
Left and right hand predictions are shown in blue and orange, with each inset comparing one hand against a gray reference at a fixed scale and viewpoint per row.
The first three rows show 3D side views; the last three show 2D image-space overlays.
A gray-only inset indicates no visible prediction within the crop.
Across occlusion, gloves, and bystanders, \share consistently recovers accurate 2D alignment and 3D hand geometry.}
\label{fig:qual}
\end{figure*}

\noindent\textbf{Hand Detection and 3D Reconstruction.}
\Cref{tab:main_full7} compares \share against monocular and stereo baselines on SHOW3D and HOT3D, where stereo \share achieves the lowest error on every 3D metric.
On SHOW3D, it reaches 98.45\% F1, 11.05\,mm Abs, and 12.66\,mm Abs-p---cutting Abs-p by 60.4\% below StereoHand and 65.5\% below FAH---while lowering MPJPE to 11.35\,mm and PA to 5.55\,mm.
On HOT3D, it reaches 12.52\,mm Abs (46.0\% below FAH and 56.3\% below StereoHand) and 13.35\,mm Abs-p alongside the best MPJPE (18.76\,mm) and PA (8.51\,mm).
With the same weights on monocular input alone, \share achieves 19.07\,mm Abs on SHOW3D and 19.94\,mm on HOT3D, outperforming every monocular baseline as well as stereo StereoHand.

\noindent\textbf{Cross-Dataset Reconstruction and Localization.}
\Cref{tab:additional_benchmarks} summarizes cross-dataset 3D accuracy across all five benchmarks alongside zero-shot localization on EHLE.
Averaged equally across the five 3D datasets, stereo \share reaches 13.51\,mm Abs-MPJPE, reducing error by 52.1\% over StereoHand (28.23\,mm) and 53.7\% over FAH (29.16\,mm), and ranking first on every dataset.
Even within the same model weights, enabling stereo cuts error sharply across all sets (20.70 to 13.51\,mm overall), including Human-1M Glove (24.84 to 18.17\,mm, versus 39.06--72.82\,mm for baselines) and EgoDemo Std (25.62 to 13.86\,mm, moving past StereoHand at 16.12\,mm).
This controlled gain shows that calibrated stereo geometry directly anchors metric hand placement where protective gloves or camera shifts disrupt appearance priors.
Supplying the same StereoViT metric depth to MiroHand~1.0 still leaves 26.3\,mm error on HOT3D and 46.7\,mm on Human-1M Glove (vs.\ 12.5 and 18.2\,mm for \share), showing that conditioning an existing multimodal model on the same metric depth does not close the gap.
On zero-shot EHLE, \share attains 91.28\% AP$_{50}$ (stereo) and 91.30\% (monocular), exceeding the strongest baseline ViDiHand2 (84.33\%) by nearly 7 percentage points and other baselines by up to 10.8 points.
The near-identical monocular and stereo AP$_{50}$ confirms that full-frame encoding preserves strong wearer localization even without depth.

\noindent\textbf{Qualitative Comparison.}
\Cref{fig:qual} compares reconstructions across six egocentric scenes spanning contact, monochrome optics, occlusion, gloves, and bystanders.
When hands clasp tightly on SHOW3D, WiLoR, FAH, and StereoHand each recover only one hand, while \share reconstructs both hands in accurate contact.
On HOT3D monochrome typing and EgoDemo Pro grasping, WiLoR, FAH, and StereoHand produce plausible 2D overlays, yet the side-view insets expose pronounced depth offsets where \share stays aligned with the 3D reference.
Under translucent plastic occlusion on Human-1M and dark gloved assembly on EHLE, WiLoR and MiroHand~1.0 miss one or both hands and ViDiHand2 distorts articulation, whereas \share preserves complete bimanual geometry.
In an unseen handover scene from \mbox{RoboCap-10k}~\cite{hughes2026robocap10k}, crop-based baselines (WiLoR and FAH) falsely reconstruct bystander hands, while full-frame encoding enables \share to isolate the wearer's two hands cleanly.

\begin{table}[t]
  \providecommand{\BenchmarkWidth}{.87\linewidth}
  \centering\captionsetup{width=\BenchmarkWidth}
  \caption{\textbf{Geometry ablation.}
    Each row trains a dedicated single-mode, single-frame variant under a shortened schedule (without unified view-dropout training).
    Depth denotes explicit stereo depth; L and R indicate views used for surface refinement.
    We report Abs, Abs-p, wrist-depth Root-Z, and wrist-relative MPJPE (mm, $\downarrow$) on SHOW3D and HOT3D, together with the two-benchmark mean Abs and its relative change versus Mono ($\Delta$).}
  \label{tab:ablations}\label{tab:error_decomp}
  \fontsize{8.1pt}{9.5pt}\selectfont
  \setlength{\tabcolsep}{2pt}
  \renewcommand{\arraystretch}{1.02}
  \setlength{\aboverulesep}{0.28ex}
  \setlength{\belowrulesep}{0.33ex}
  \newcommand{\SHaReOn}{{\usefont{U}{pzd}{m}{n}\char51}}
  \newcommand{\SHaReOff}{{\usefont{U}{pzd}{m}{n}\char55}}
  \begin{tabular*}{\BenchmarkWidth}{@{\extracolsep{\fill}}lccccccccccccc@{}}
    \toprule
    \multirow{2}{*}{\textbf{Input}} & \multirow{2}{*}{\textbf{Depth}} &
    \multicolumn{2}{c}{\textbf{View}} &
    \multicolumn{4}{c}{\textbf{SHOW3D}} &
    \multicolumn{4}{c}{\textbf{HOT3D}} &
    \multicolumn{2}{c@{}}{\textbf{Mean}} \\
    \cmidrule(lr){3-4}\cmidrule(lr){5-8}\cmidrule(lr){9-12}\cmidrule(l){13-14}
    & & L & R & Abs & Abs-p & Root-Z & MPJPE & Abs & Abs-p & Root-Z & MPJPE & Abs & $\Delta$\,(\%) \\
    \midrule
    Mono & \SHaReOff & \SHaReOn & \SHaReOff & 18.79 & 20.19 & 11.22 & 12.69 & 18.87 & 19.31 & 11.55 & \textbf{18.13} & 18.83 & --- \\
    Stereo & \SHaReOff & \SHaReOn & \SHaReOn & \underline{11.43} & \underline{13.33} & \underline{4.89} & 11.57 & \underline{12.99} & 13.45 & \textbf{7.84} & 18.60 & \underline{12.21} & \underline{$-$35.2} \\
    Stereo & \SHaReOn & \SHaReOff & \SHaReOff & 13.59 & 15.48 & 5.53 & 12.22 & 15.00 & 16.62 & 8.23 & 19.45 & 14.30 & $-$24.1 \\
    Stereo & \SHaReOn & \SHaReOn & \SHaReOff & 12.19 & 14.13 & 5.00 & \underline{11.53} & 13.01 & \underline{13.40} & \underline{8.09} & 19.14 & 12.60 & $-$33.1 \\
    \midrule
    Stereo & \SHaReOn & \SHaReOn & \SHaReOn & \textbf{11.25} & \textbf{12.43} & \textbf{4.42} & \textbf{11.50} & \textbf{12.77} & \textbf{13.06} & 8.28 & \underline{18.14} & \textbf{12.01} & \textbf{$-$36.2} \\
    \bottomrule
  \end{tabular*}
\end{table}

\subsection{Ablation Studies}
\label{sec:ablations}

\begin{figure*}[t]
\centering
\includegraphics[width=\linewidth]{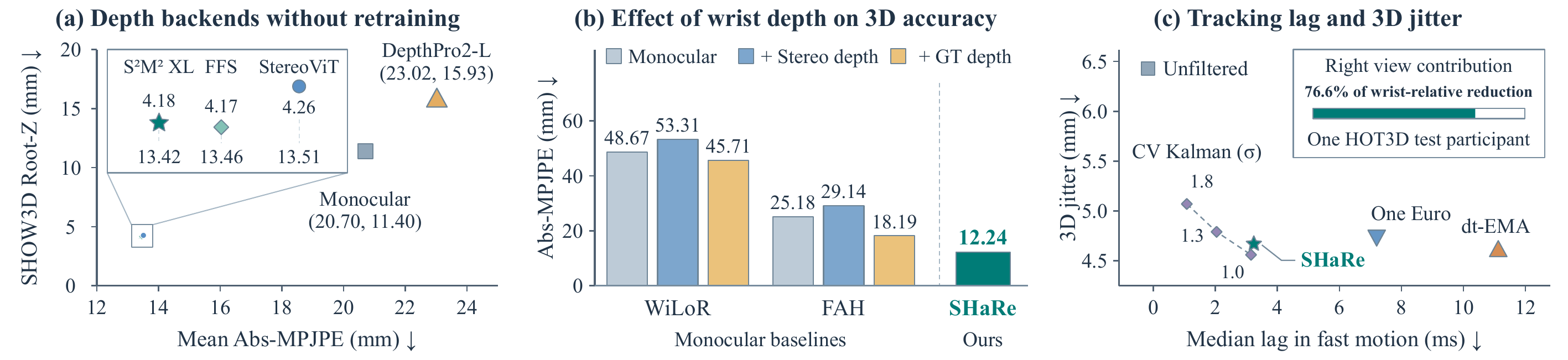}
\caption{
\textbf{Spatial accuracy and temporal stability of 3D hand reconstruction.}
\textbf{(a) Depth estimator generalization:} five-benchmark mean Abs-MPJPE vs.\ SHOW3D wrist-depth error (Root-Z) across depth backends without retraining.
\textbf{(b) Wrist depth substitution:} on a matched multi-dataset evaluation subset, translating monocular predictions along their predicted wrist ray to stereo-estimated or ground-truth depth still leaves baselines far behind \share (12.24\,mm).
\textbf{(c) Temporal stability:} SHOW3D 3D jitter vs.\ velocity-projected fast-motion lag; CV Kalman ($\sigma_a{=}1.0$) reaches slightly lower lag and jitter on SHOW3D at the cost of $+13.5\%$ reversal error degradation ($+9.4\%$ three-dataset mean in \cref{tab:study_a}).
The HOT3D inset shows that right-view cues drive 76.6\% of the surface refiner's wrist-relative error reduction.}
\label{fig:quant}
\end{figure*}

We analyze the design of \share across \cref{tab:ablations,tab:study_a,tab:backend_swap} and \cref{fig:quant}.

\noindent\textbf{Stereo Geometry and Dual-Eye Surface Refinement.}
Lifting monocular predictions with stereo depth fails to solve metric 3D estimation (\cref{fig:quant}b): on a matched multi-dataset subset, translating predictions along the wrist ray to stereo surface depth increases error for WiLoR (48.67 to 53.31\,mm) and FAH (25.18 to 29.14\,mm), and even oracle ground-truth wrist depth (45.71 and 18.19\,mm) or full 3D wrist placement (36.10 and 17.23\,mm) leaves them far behind \share (12.24\,mm), because surface depth misses interior bones and leaves orientation and articulation ungrounded.
\Cref{tab:ablations} ablates explicit depth and dual-eye refinement across dedicated single-frame variants.
Adding metric depth cuts SHOW3D Root-Z error by more than half (11.22 to 5.00\,mm, rows 1 vs.\ 4), while adding left- and dual-eye refinement to depth-only decoding (rows 3 to 5) monotonically lowers Abs, Abs-p, and MPJPE across both benchmarks, with right-view cues driving 76.6\% of the refiner's wrist-relative reduction on HOT3D (\cref{fig:quant}c, inset).
Even on monochrome HOT3D---where sparse stereo edges out full dense depth on Root-Z (7.84 vs.\ 8.28\,mm) and dedicated Mono matches full MPJPE within 0.01\,mm---the full model achieves the lowest Abs and Abs-p on both sets ($-36.2\%$ mean Abs vs.\ Mono).
Notably, even without dense depth, dual-eye refinement reduces mean Abs by 35.2\% over Mono (18.83 to 12.21\,mm), closely approaching the full model's 12.01\,mm, while dense depth further lowers Abs-p on both benchmarks, confirming that dense depth anchors global placement while calibrated binocular projection resolves articulation.

\begin{temporalfigure}
\centering
\includegraphics[width=\linewidth]{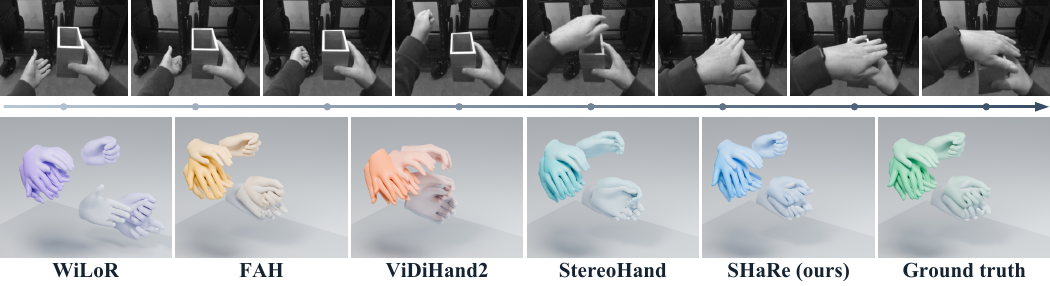}
\caption{\textbf{Temporal motion comparison during object manipulation on SHOW3D.}
\textbf{Top:} Eight frames sampled at 0.2\,s intervals.
\textbf{Bottom:} Overlaid meshes of the reaching left hand at the same instants (light to dark over time, shared viewpoint and scale) for WiLoR, FAH, ViDiHand2, StereoHand, \share, and ground truth.
Monocular baselines exhibit pose jumps (WiLoR), trajectory offsets (FAH), or depth drift (ViDiHand2), and StereoHand distorts mid-reach articulation, whereas \share closely follows the ground-truth trajectory.}
\Description{Eight frames show a left hand reaching over a box held by the right hand. Six side-by-side panels compare overlaid 3D hand meshes across time for WiLoR, FAH, ViDiHand2, StereoHand, SHaRe, and ground truth.}
\label{fig:temporal_qual}
\end{temporalfigure}

\begin{table}[t]
  \providecommand{\BenchmarkWidth}{.87\linewidth}
  \centering\captionsetup{width=\BenchmarkWidth}
  \caption{\textbf{Temporal stability and motion fidelity.}
    Relative changes from raw single-frame predictions are averaged over SHOW3D (subsampled to 30\,fps), HOT3D, and Human-1M Glove (Glove).
    Jitter Red.\ gives three-dataset mean reductions in all-joint and fingertip jitter (mean 3D second-difference magnitude); Tip Vel.\ Red.\ breaks down fingertip velocity error reduction per dataset and overall.
    $\Delta$Abs measures mean changes in overall Abs, fast motion ($>300$\,mm/s), the top acceleration decile, and reversals (Rev., direction-change frames).
    Lag is the mean of median velocity-projected delays during fast motion (ideal 0).
    EMA uses $\tau{=}25$\,ms, One Euro $f_c{=}6$\,Hz and $\beta{=}80$, and Kalman $\sigma_a{=}1$\,m/s$^2$.}
  \label{tab:study_a}
  \fontsize{8.1pt}{9.5pt}\selectfont
  \setlength{\tabcolsep}{2pt}
  \renewcommand{\arraystretch}{1.02}
  \setlength{\aboverulesep}{0.28ex}
  \setlength{\belowrulesep}{0.33ex}
  \begin{tabular*}{\BenchmarkWidth}{@{\extracolsep{\fill}}lccccccccccc@{}}
    \toprule
    \multirow{2}{*}{\textbf{Filter}} &
    \multicolumn{2}{c}{\textbf{Jitter Red.\ (\%)} $\uparrow$} &
    \multicolumn{4}{c}{\textbf{Tip Vel.\ Red.\ (\%)} $\uparrow$} &
    \multicolumn{4}{c}{\textbf{$\Delta$Abs (\%)} $\downarrow$} & \textbf{Lag} \\
    \cmidrule(lr){2-3}\cmidrule(lr){4-7}\cmidrule(lr){8-11}
    & All & Tip & SHOW3D & HOT3D & Glove & Mean & All & Fast & Accel. & Rev. & (ms)\,$\downarrow$ \\
    \midrule
    EMA & 21.6 & 22.8 & \underline{17.5} & \underline{20.3} & 4.2 & \underline{14.0} & +3.1 & +9.0 & +12.2 & \underline{0.0} & 9.68 \\
    One Euro & 21.0 & 21.9 & 16.0 & 17.7 & \underline{6.3} & 13.3 & \underline{+1.3} & +3.9 & \underline{+5.3} & +0.4 & 7.24 \\
    CV Kalman & \underline{23.0} & \underline{25.0} & 15.2 & 19.4 & 4.5 & 13.0 & +1.6 & \underline{+3.5} & +10.0 & +9.4 & \textbf{3.46} \\
    \midrule
    \textbf{Ours} & \textbf{24.4} & \textbf{30.1} & \textbf{22.1} & \textbf{25.9} & \textbf{10.5} & \textbf{19.5} & \textbf{0.0} & \textbf{+1.3} & \textbf{+1.9} & \textbf{$-$0.5} & \underline{4.46} \\
    \bottomrule
  \end{tabular*}
\end{table}

\noindent\textbf{Causal Temporal Refinement.}
\Cref{tab:study_a} and \cref{fig:quant}c compare our 0.14M-parameter causal temporal refiner against EMA, One Euro~\cite{casiez2012oneeuro}, and constant-velocity Kalman~\cite{kalman1960filter}.
All three classical filters degrade overall 3D accuracy ($+1.3\%$ to $+3.1\%$): EMA and One Euro add substantial lag and fast-motion error, while Kalman lowers lag at the cost of severe reversal ($+9.4\%$) and acceleration ($+10.0\%$) degradation.
In contrast, our refiner delivers the largest mean reductions in joint jitter (24.4\%), fingertip jitter (30.1\%), and fingertip velocity error (19.5\%, leading all three datasets) while preserving overall accuracy (0.0\% $\Delta$Abs), keeping fast-motion impact minimal ($+1.3\%$) with no reversal degradation ($-0.5\%$), and maintaining low lag (4.46\,ms mean; 3.24\,ms on SHOW3D in \cref{fig:quant}c, where Kalman's slightly lower lag and jitter reflect its $+13.5\%$ SHOW3D reversal penalty).
Conditioning pose-space updates on motion cues and predictive uncertainty thus improves the smoothness--lag trade-off at negligible sequential overhead.
\Cref{fig:temporal_qual} further shows that during fast reaching, baselines suffer pose jumps (WiLoR), depth offsets (FAH), collapsed depth trajectories (ViDiHand2), or mid-reach distortion (StereoHand), whereas \share tracks ground truth smoothly.

\begin{table}[t]
  \providecommand{\BenchmarkWidth}{.87\linewidth}
  \centering\captionsetup{width=\BenchmarkWidth}
  \caption{\textbf{SHaRe accuracy and efficiency.}
    Mean errors average equally over the five 3D sets in \ifdefined\cref\cref{tab:additional_benchmarks}\else Table~2\fi.
    FFS and S$^2$M$^2$ XL replace StereoViT without retraining. Sparse (Ours) uses binocular surface refinement without a dense depth estimator (separate weights); Mono RGB uses the unified dense checkpoint (with the matcher resident in memory) without invoking stereo matching.
    On an RTX PRO 5000 Blackwell (mixed precision), we time warmed 96-frame clips including transfers, pre-, and postprocessing, reporting latency (ms/frame), throughput (FPS), and peak PyTorch allocated memory (GiB) at batch sizes 1 and 8.}
  \label{tab:backend_swap}\label{tab:efficiency}
  \fontsize{8.1pt}{9.5pt}\selectfont
  \setlength{\tabcolsep}{2pt}
  \renewcommand{\arraystretch}{1.02}
  \setlength{\aboverulesep}{0.28ex}
  \setlength{\belowrulesep}{0.33ex}
  \begin{tabular*}{\BenchmarkWidth}{@{\extracolsep{\fill}}llcccccccc@{}}
    \toprule
    \multirow{2}{*}{\textbf{Input}} & \multirow{2}{*}{\textbf{Geometry}} &
    \multicolumn{3}{c}{\textbf{Mean Error (mm)} $\downarrow$} &
    \multicolumn{3}{c}{\textbf{Batch 1}} &
    \multicolumn{2}{c@{}}{\textbf{Batch 8}} \\
    \cmidrule(lr){3-5}\cmidrule(lr){6-8}\cmidrule(l){9-10}
    & & Abs & Abs-p & Root-Z & ms/frame\,$\downarrow$ & FPS\,$\uparrow$ & GiB\,$\downarrow$ & FPS\,$\uparrow$ & GiB\,$\downarrow$ \\
    \midrule
    \multirow{2}{*}{Mono} & RGB only & 20.70 & 21.42 & 14.61 & \textbf{19.32} & \textbf{51.76} & \underline{2.29} & \textbf{141.64} & \underline{2.61} \\
     & DepthPro2-L & 23.02 & 23.70 & 17.83 & 32.07 & 31.18 & 2.82 & 54.12 & 3.04 \\
    \midrule
    \multirow{4}{*}{Stereo} & Sparse (Ours) & 14.13 & 14.80 & 9.27 & \underline{19.92} & \underline{50.19} & \textbf{1.42} & \underline{134.41} & \textbf{1.89} \\
     & StereoViT & 13.51 & 14.19 & 8.60 & 56.35 & 17.75 & 2.38 & 38.26 & 3.16 \\
     & FFS & \underline{13.46} & \underline{14.12} & \underline{8.47} & 60.16 & 16.62 & 2.97 & 33.32 & 13.80 \\
     & S$^2$M$^2$ XL & \textbf{13.42} & \textbf{14.09} & \textbf{8.40} & 92.57 & 10.80 & 3.39 & 12.56 & 6.66 \\
    \bottomrule
  \end{tabular*}
\end{table}

\noindent\textbf{Geometry Sources and Efficiency.}
\Cref{tab:backend_swap} and \cref{fig:quant}a evaluate interchangeable geometry sources and speed--accuracy trade-offs.
Swapping StereoViT for Fast-Foun\-da\-tion\-Ste\-reo (FFS)~\cite{wen2025fastfoundationstereo} or S$^2$M$^2$ XL~\cite{min2025s2m2} without retraining preserves accuracy and further lowers mean Abs (13.51 to 13.42\,mm) and Root-Z (8.60 to 8.40\,mm), whereas monocular metric depth from \mbox{DepthPro2-L}~\cite{hu2026depthpro2} (without stereo warp cues) raises error from 20.70 to 23.02\,mm due to scale drift.
Removing dense depth altogether, our sparse-stereo variant retains 91.4\% of the stereo gain (14.13 vs.\ 13.51\,mm Abs) at near-monocular speed: 50.19\,FPS and 1.42\,GiB at batch 1 ($2.8\times$ faster than StereoViT), scaling to 134.41\,FPS and 1.89\,GiB at batch 8 ($3.5\times$ StereoViT).
Decoupling hand reconstruction via an explicit geometric interface thus provides both zero-retrain backend interchangeability and a high-throughput depth-free option.

\noindent\textbf{Hard Regimes and Failure Modes.}
Across our five 3D benchmarks, closely interacting hands (minimum inter-hand joint distance $<80$\,mm) remain accurate at 10.3--14.8\,mm Abs, comparable to full-set averages and confirming that full-frame binocular refinement stays robust under tight bimanual contact.
In contrast, worst-5\% tail errors concentrate in two regimes: heavily truncated hands ($>50\%$ of annotated joints outside the frame) and thick protective gloves (64.7\,mm worst-5\% Abs on Human-1M Glove).
Remaining errors thus arise mainly when severe visibility loss and non-anthropomorphic glove geometry degrade both depth estimation and articulation, pointing to wider-FOV optics and broader gloved data as the primary levers for future improvement.

\section{Conclusion}
\label{sec:conclusion}

We presented \share, a unified framework for online metric 3D hand reconstruction from egocentric video.
By combining an explicit metric depth interface with dual-eye surface refinement and a compact causal temporal refiner, \share recovers accurate global hand placement and finger articulation across diverse cameras and gloved hands while supporting monocular inference, interchangeable stereo backends, and fast sparse-stereo deployment.
Together, these properties make \share a practical foundation for turning large-scale egocentric video into metrically accurate 3D hand supervision for robot manipulation.

\noindent\textbf{Limitations.}
Stereo reconstruction assumes calibrated, synchronized camera intrinsics and extrinsics; when stereo is unavailable, \share falls back to monocular inference given intrinsics alone.
As our tail audit indicates, severe image-border truncation and bulky work gloves remain challenging, and frozen dense stereo matching accounts for most of the stereo runtime (though our sparse-stereo variant largely removes this overhead).
Finally, \share reconstructs hands in camera coordinates; lifting trajectories into a consistent world frame requires pairing with camera tracking or SLAM, which we leave to future work.


{\small\begin{thebibliography}{41}
\providecommand{\natexlab}[1]{#1}
\providecommand{\url}[1]{\texttt{#1}}
\expandafter\ifx\csname urlstyle\endcsname\relax
  \providecommand{\doi}[1]{doi: #1}\else
  \providecommand{\doi}{doi: \begingroup \urlstyle{rm}\Url}\fi

\bibitem[Banerjee et~al.(2025)Banerjee, Shkodrani, Moulon, Hampali, Han, Zhang,
  Zhang, Fountain, Miller, Basol, Newcombe, Wang, Engel, and
  Hodan]{banerjee2025hot3d}
Prithviraj Banerjee, Sindi Shkodrani, Pierre Moulon, Shreyas Hampali, Shangchen
  Han, Fan Zhang, Linguang Zhang, Jade Fountain, Edward Miller, Selen Basol,
  Richard Newcombe, Robert Wang, Jakob~Julian Engel, and Tomas Hodan.
\newblock {HOT3D: Hand and Object Tracking in 3D from Egocentric Multi-View
  Videos}.
\newblock In \emph{Proceedings of the IEEE/CVF Conference on Computer Vision
  and Pattern Recognition (CVPR)}, pages 7061--7071, 2025.

\bibitem[Cao(2026)]{fah2026}
Jinkun Cao.
\newblock {Fast and Accurate Hand Estimation in Pixels, Interaction and World
  Space}.
\newblock \emph{arXiv preprint arXiv:2611.07711}, 2026.

\bibitem[Casiez et~al.(2012)Casiez, Roussel, and Vogel]{casiez2012oneeuro}
G{\'e}ry Casiez, Nicolas Roussel, and Daniel Vogel.
\newblock {1\texteuro{} Filter: A Simple Speed-based Low-pass Filter for Noisy
  Input in Interactive Systems}.
\newblock In \emph{Proceedings of the SIGCHI Conference on Human Factors in
  Computing Systems (CHI)}, pages 2527--2530, 2012.

\bibitem[Dong et~al.(2024)Dong, Chharia, Gou, Vicente~Carrasco, and De~la
  Torre]{dong2024hamba}
Haoye Dong, Aviral Chharia, Wenbo Gou, Francisco Vicente~Carrasco, and Fernando
  De~la Torre.
\newblock {Hamba: Single-view 3D Hand Reconstruction with Graph-guided
  Bi-Scanning Mamba}.
\newblock In \emph{Advances in Neural Information Processing Systems
  (NeurIPS)}, pages 2127--2160, 2024.

\bibitem[Han et~al.(2022)Han, Wu, Zhang, Liu, Zhang, Wang, Si, Zhang, Cai,
  Hodan, Cabezas, Tran, Akbay, Yu, Keskin, and Wang]{han2022umetrack}
Shangchen Han, Po-chen Wu, Yubo Zhang, Beibei Liu, Linguang Zhang, Zheng Wang,
  Weiguang Si, Peizhao Zhang, Yujun Cai, Tomas Hodan, Randi Cabezas, Luan Tran,
  Muzaffer Akbay, Tsz-Ho Yu, Cem Keskin, and Robert Wang.
\newblock {UmeTrack: Unified Multi-View End-to-End Hand Tracking for VR}.
\newblock In \emph{SIGGRAPH Asia 2022 Conference Papers}, pages 50:1--50:9,
  2022.

\bibitem[Hu et~al.(2026)Hu, Mihajlovic, Duong, Lipson, Dong, Delaunoy, Richter,
  and Koltun]{hu2026depthpro2}
Peiyun Hu, Marko Mihajlovic, Lyndon Duong, Lahav Lipson, Wei Dong, Ama{\"e}l
  Delaunoy, Stephan~R. Richter, and Vladlen Koltun.
\newblock {Depth Pro 2: Sharp and Temporally Consistent Metric Monocular
  Depth}.
\newblock \emph{arXiv preprint arXiv:2611.26603}, 2026.

\bibitem[Hughes et~al.(2026)Hughes, Ali, Bhardwaj, Akhibi, Dravin, Sharma, Cho,
  Lee, Luo, Yu, Victor, Young, Cho, Adeniji, and Liu]{hughes2026robocap10k}
Kheri Hughes, Qasim Ali, Nikash Bhardwaj, Owen Akhibi, Niresh Dravin, Vivek
  Sharma, Sam Cho, Ethan Lee, Paul Luo, Sunny Yu, Jonathan Victor, Amanda
  Young, Michael Cho, Ademi Adeniji, and Vincent Liu.
\newblock {RoboCap-10k: A Metrically Accurate Egocentric Dataset for Robot
  Learning}.
\newblock \emph{arXiv preprint arXiv:2611.26916}, 2026.

\bibitem[Kalman(1960)]{kalman1960filter}
R.~E. Kalman.
\newblock {A New Approach to Linear Filtering and Prediction Problems}.
\newblock \emph{Journal of Basic Engineering}, 82\penalty0 (1):\penalty0
  35--45, 1960.

\bibitem[Kareer et~al.(2025)Kareer, Patel, Punamiya, Mathur, Cheng, Wang,
  Hoffman, and Xu]{kareer2025egomimic}
Simar Kareer, Dhruv Patel, Ryan Punamiya, Pranay Mathur, Shuo Cheng, Chen Wang,
  Judy Hoffman, and Danfei Xu.
\newblock {EgoMimic: Scaling Imitation Learning via Egocentric Video}.
\newblock In \emph{IEEE International Conference on Robotics and Automation
  (ICRA)}, pages 13226--13233, 2025.

\bibitem[Kendall and Gal(2017)]{kendall2017uncertainties}
Alex Kendall and Yarin Gal.
\newblock {What Uncertainties Do We Need in Bayesian Deep Learning for Computer
  Vision?}
\newblock In \emph{Advances in Neural Information Processing Systems
  (NeurIPS)}, pages 5574--5584, 2017.

\bibitem[{Lightwheel}(2026)]{lightwheel2026egosuite}
{Lightwheel}.
\newblock {EgoSuite-Open100K: A Fully Annotated Open Egocentric Human Dataset}.
\newblock
  \url{https://huggingface.co/collections/LightwheelAI/egosuite-open100k},
  2026.

\bibitem[Lin et~al.(2026)Lin, Zhang, Li, Jing, Yan, Wang, Liu, and
  Zhang]{lin2026omnihands}
Dixuan Lin, Yuxiang Zhang, Mengcheng Li, Wei Jing, Qi Yan, Qianying Wang, Yebin
  Liu, and Hongwen Zhang.
\newblock {OmniHands: Robust Motion Capture of Interactive Hands via A
  Versatile Transformer}.
\newblock \emph{ACM Transactions on Graphics}, 45\penalty0 (5):\penalty0
  166:1--166:17, 2026.

\bibitem[Liu et~al.(2026)Liu, Wang, Li, Zhao, Cai, Jin, Liu, Liu, Huang, Pan,
  and Li]{liu2026aceegohand}
Yufei Liu, Xixi Wang, Hao Li, Ganlong Zhao, Kaitong Cai, Chengkai Jin, Chunxiao
  Liu, Jianbo Liu, Siyuan Huang, Xingang Pan, and Hongsheng Li.
\newblock {ACE-Ego-Hand: Repurposing Video Diffusion Models for
  Occlusion-Robust Egocentric 3D Hand Motion Recovery}.
\newblock \emph{arXiv preprint arXiv:2608.20308}, 2026.

\bibitem[Luo et~al.(2026)Luo, Feng, Zhang, Zheng, Wang, Yuan, Liu, Xu, Xu, Jin,
  and Lu]{luo2025beingh0}
Hao Luo, Yicheng Feng, Wanpeng Zhang, Sipeng Zheng, Ye Wang, Haoqi Yuan,
  Jiazheng Liu, Chaoyi Xu, Haiweng Xu, Qin Jin, and Zongqing Lu.
\newblock {Vision-Language-Action Pretraining from Large-Scale Human Videos}.
\newblock In \emph{Proceedings of the International Conference on Machine
  Learning (ICML)}, pages 82265--82293, 2026.

\bibitem[Min et~al.(2025)Min, Jeon, Kim, and Choi]{min2025s2m2}
Junhong Min, Youngpil Jeon, Jimin Kim, and Minyong Choi.
\newblock {S$^2$M$^2$: Scalable Stereo Matching Model for Reliable Depth
  Estimation}.
\newblock In \emph{Proceedings of the IEEE/CVF International Conference on
  Computer Vision (ICCV)}, pages 26729--26739, 2025.

\bibitem[Moon(2023)]{moon2023interwild}
Gyeongsik Moon.
\newblock {Bringing Inputs to Shared Domains for 3D Interacting Hands Recovery
  in the Wild}.
\newblock In \emph{Proceedings of the IEEE/CVF Conference on Computer Vision
  and Pattern Recognition (CVPR)}, pages 17028--17037, 2023.

\bibitem[{NVIDIA}(2026)]{nvidia2026human1m}
{NVIDIA}.
\newblock {Human-1M: Scaling Physical AI through Human Experience}.
\newblock
  \url{https://huggingface.co/datasets/nvidia/PhysicalAI-Human-1M-100K}, 2026.

\bibitem[Pang et~al.(2026)Pang, Hong, Zhao, Ji, Liu, Hu, Zhou, Qian, Chen, and
  Liu]{ropedia2026ehle}
Hui~En Pang, Fangzhou Hong, Hanfei Zhao, Xinhao Ji, Tianqi Liu, Kairui Hu, Bo
  Zhou, Rui Qian, Zhaoxi Chen, and Ziwei Liu.
\newblock {Ego Hands' Last Exam}.
\newblock \emph{arXiv preprint arXiv:2612.05796}, 2026.

\bibitem[Pavlakos et~al.(2024)Pavlakos, Shan, Radosavovic, Kanazawa, Fouhey,
  and Malik]{pavlakos2024hamer}
Georgios Pavlakos, Dandan Shan, Ilija Radosavovic, Angjoo Kanazawa, David
  Fouhey, and Jitendra Malik.
\newblock {Reconstructing Hands in 3D with Transformers}.
\newblock In \emph{Proceedings of the IEEE/CVF Conference on Computer Vision
  and Pattern Recognition (CVPR)}, pages 9826--9836, 2024.

\bibitem[Potamias et~al.(2025)Potamias, Zhang, Deng, and
  Zafeiriou]{potamias2025wilor}
Rolandos~Alexandros Potamias, Jinglei Zhang, Jiankang Deng, and Stefanos
  Zafeiriou.
\newblock {WiLoR: End-to-end 3D Hand Localization and Reconstruction
  in-the-wild}.
\newblock In \emph{Proceedings of the IEEE/CVF Conference on Computer Vision
  and Pattern Recognition (CVPR)}, pages 12242--12254, 2025.

\bibitem[Prakash et~al.(2024)Prakash, Tu, Chang, and
  Gupta]{prakash2024wildhands}
Aditya Prakash, Ruisen Tu, Matthew Chang, and Saurabh Gupta.
\newblock {3D Hand Pose Estimation in Everyday Egocentric Images}.
\newblock In \emph{Proceedings of the European Conference on Computer Vision
  (ECCV)}, pages 183--202, 2024.

\bibitem[Ren et~al.(2026{\natexlab{a}})Ren, Song, Zhao, Wang, Liu, Dai, Guo,
  Shen, Yu, Lu, and Dong]{ren2026infinihand}
Kerui Ren, Kaiwen Song, Weiguang Zhao, Yuxi Wang, Yufei Liu, Bo Dai, Haoyu Guo,
  Chunhua Shen, Mulin Yu, Tao Lu, and Junting Dong.
\newblock {InfiniHand: Streaming World-Space Hand Motion Estimation from
  Egocentric Video}.
\newblock \emph{arXiv preprint arXiv:2609.35743}, 2026{\natexlab{a}}.

\bibitem[Ren et~al.(2026{\natexlab{b}})Ren, Xu, Wang, Zhong, Song, Yu, Lu, and
  Dai]{ren2026stereohand}
Kerui Ren, Linning Xu, Tenghui Wang, Weipeng Zhong, Kaiwen Song, Mulin Yu, Tao
  Lu, and Bo Dai.
\newblock {StereoHand: Geometry-Aware Hand Motion Reconstruction from
  Egocentric Stereo Videos}.
\newblock \emph{arXiv preprint arXiv:2611.36203}, 2026{\natexlab{b}}.

\bibitem[Rim et~al.(2026)Rim, Harris, Copple, Han, Xie, Shugurov, An, Wen,
  Wong, Hodan, and He]{show3d2026}
Patrick Rim, Kevin Harris, Braden Copple, Shangchen Han, Xu Xie, Ivan Shugurov,
  Sizhe An, He Wen, Alex Wong, Tomas Hodan, and Kun He.
\newblock {SHOW3D: Capturing Scenes of 3D Hands and Objects in the Wild}.
\newblock In \emph{Proceedings of the IEEE/CVF Conference on Computer Vision
  and Pattern Recognition (CVPR)}, pages 7111--7120, 2026.

\bibitem[Romero et~al.(2017)Romero, Tzionas, and Black]{romero2017mano}
Javier Romero, Dimitrios Tzionas, and Michael~J. Black.
\newblock {Embodied Hands: Modeling and Capturing Hands and Bodies Together}.
\newblock \emph{ACM Transactions on Graphics (Proc. SIGGRAPH Asia)},
  36\penalty0 (6):\penalty0 245:1--245:17, 2017.

\bibitem[Sim{\'e}oni et~al.(2026)Sim{\'e}oni, Vo, Seitzer, Baldassarre, Oquab,
  Jose, Khalidov, Szafraniec, Yi, Ramamonjisoa, Massa, Haziza, Wehrstedt, Wang,
  Darcet, Moutakanni, Sentana, Roberts, Vedaldi, Tolan, Brandt, Couprie,
  Mairal, J{\'e}gou, Labatut, and Bojanowski]{simeoni2026dinov3}
Oriane Sim{\'e}oni, Huy~V. Vo, Maximilian Seitzer, Federico Baldassarre, Maxime
  Oquab, Cijo Jose, Vasil Khalidov, Marc Szafraniec, Seungeun Yi, Micha{\"e}l
  Ramamonjisoa, Francisco Massa, Daniel Haziza, Luca Wehrstedt, Jianyuan Wang,
  Timoth{\'e}e Darcet, Th{\'e}o Moutakanni, Leonel Sentana, Claire Roberts,
  Andrea Vedaldi, Jamie Tolan, John Brandt, Camille Couprie, Julien Mairal,
  Herv{\'e} J{\'e}gou, Patrick Labatut, and Piotr Bojanowski.
\newblock {DINOv3}.
\newblock \emph{Transactions on Machine Learning Research (TMLR)}, 2026.

\bibitem[Valassakis and Garcia-Hernando(2024)]{valassakis2024handdgp}
Eugene Valassakis and Guillermo Garcia-Hernando.
\newblock {HandDGP: Camera-Space Hand Mesh Prediction with Differentiable
  Global Positioning}.
\newblock In \emph{Proceedings of the European Conference on Computer Vision
  (ECCV)}, pages 479--496, 2024.

\bibitem[Wang et~al.(2026{\natexlab{a}})Wang, Jin, Liu, Ouyang, Wei, Zeng,
  Huang, Shen, and Pan]{wang2026vidihand}
Yuxi Wang, Chengkai Jin, Yufei Liu, Wenqi Ouyang, Tianyi Wei, Zhiwei Zeng,
  Siyuan Huang, Zhiqi Shen, and Xingang Pan.
\newblock {ViDiHand: The Surprising Effectiveness of Video Diffusion Models for
  Hand Motion Reconstruction}.
\newblock In \emph{Advances in Neural Information Processing Systems
  (NeurIPS)}, 2026{\natexlab{a}}.

\bibitem[Wang et~al.(2026{\natexlab{b}})Wang, Liu, Jin, Chen, Ouyang, Wei, Ren,
  Huang, Shen, Li, and Pan]{wang2026vidihand2}
Yuxi Wang, Yufei Liu, Chengkai Jin, Qingyue Chen, Wenqi Ouyang, Tianyi Wei,
  Kerui Ren, Siyuan Huang, Zhiqi Shen, Hongsheng Li, and Xingang Pan.
\newblock {ViDiHand2: Unifying Video Diffusion Priors and Hand Geometry for 3D
  Hand Motion Reconstruction in the Wild}.
\newblock \emph{arXiv preprint arXiv:2611.30597}, 2026{\natexlab{b}}.

\bibitem[Wen et~al.(2026)Wen, Dewan, and
  Birchfield]{wen2025fastfoundationstereo}
Bowen Wen, Shaurya Dewan, and Stan Birchfield.
\newblock {Fast-FoundationStereo: Real-Time Zero-Shot Stereo Matching}.
\newblock In \emph{Proceedings of the IEEE/CVF Conference on Computer Vision
  and Pattern Recognition (CVPR)}, pages 7513--7524, 2026.

\bibitem[Wu et~al.(2026)Wu, Wang, Yang, Yang, Adalibieke, Jiang, Komura, Liao,
  and Wang]{wu2026mirohand}
Yifan Wu, Boran Wang, Zijing Yang, Yuyang Yang, Jianibieke Adalibieke, Jiaxi
  Jiang, Taku Komura, Zhouyingcheng Liao, and Wenjia Wang.
\newblock {MiroHand: A Unified Multimodal Model for Egocentric Hand
  Reconstruction}.
\newblock \emph{arXiv preprint arXiv:2612.18207}, 2026.

\bibitem[Yang et~al.(2023)Yang, Xu, Zhong, Zhan, Wang, Wu, and
  Lu]{yang2023poem}
Lixin Yang, Jian Xu, Licheng Zhong, Xinyu Zhan, Zhicheng Wang, Kejian Wu, and
  Cewu Lu.
\newblock {POEM: Reconstructing Hand in a Point Embedded Multi-View Stereo}.
\newblock In \emph{Proceedings of the IEEE/CVF Conference on Computer Vision
  and Pattern Recognition (CVPR)}, pages 21108--21117, 2023.

\bibitem[Yang et~al.(2025)Yang, Zhong, Zhu, Zhan, Kong, Xu, and
  Lu]{yang2025poemv2}
Lixin Yang, Licheng Zhong, Pengxiang Zhu, Xinyu Zhan, Junxiao Kong, Jian Xu,
  and Cewu Lu.
\newblock {Multi-View Hand Reconstruction with a Point-Embedded Transformer}.
\newblock \emph{IEEE Transactions on Pattern Analysis and Machine Intelligence
  (TPAMI)}, 47\penalty0 (11):\penalty0 10680--10695, 2025.

\bibitem[Yang et~al.(2026)Yang, Yu, Wu, Yan, Li, Cheng, Zou, Fang, Cheng, Qiu,
  Yin, Liu, Han, Lu, and Wang]{yang2025egovla}
Ruihan Yang, Qinxi Yu, Yecheng Wu, Rui Yan, Borui Li, An-Chieh Cheng, Xueyan
  Zou, Yunhao Fang, Xuxin Cheng, Ri-Zhao Qiu, Hongxu Yin, Sifei Liu, Song Han,
  Yao Lu, and Xiaolong Wang.
\newblock {EgoVLA: Learning Vision-Language-Action Models from Egocentric Human
  Videos}.
\newblock In \emph{IEEE/RSJ International Conference on Intelligent Robots and
  Systems (IROS)}, 2026.

\bibitem[Yin et~al.(2023)Yin, Zhang, Chen, Cai, Yu, Wang, Chen, and
  Shen]{yin2023metric3d}
Wei Yin, Chi Zhang, Hao Chen, Zhipeng Cai, Gang Yu, Kaixuan Wang, Xiaozhi Chen,
  and Chunhua Shen.
\newblock {Metric3D: Towards Zero-shot Metric 3D Prediction from A Single
  Image}.
\newblock In \emph{Proceedings of the IEEE/CVF International Conference on
  Computer Vision (ICCV)}, pages 9043--9053, 2023.

\bibitem[Yu et~al.(2025)Yu, Zafeiriou, and Birdal]{yu2025dynhamr}
Zhengdi Yu, Stefanos Zafeiriou, and Tolga Birdal.
\newblock {Dyn-HaMR: Recovering 4D Interacting Hand Motion from a Dynamic
  Camera}.
\newblock In \emph{Proceedings of the IEEE/CVF Conference on Computer Vision
  and Pattern Recognition (CVPR)}, pages 27716--27726, 2025.

\bibitem[Zhang et~al.(2026)Zhang, Gavryushin, Schiele, Pollefeys, and
  Xu]{zhang2026stereovit}
Dingxi Zhang, Alexey Gavryushin, Bernt Schiele, Marc Pollefeys, and Haofei Xu.
\newblock {StereoViT: Stereo Vision Transformer for Robust Robot Manipulation}.
\newblock \emph{arXiv preprint arXiv:2612.07985}, 2026.

\bibitem[Zhang et~al.(2025)Zhang, Deng, Ma, and Potamias]{zhang2025hawor}
Jinglei Zhang, Jiankang Deng, Chao Ma, and Rolandos~Alexandros Potamias.
\newblock {HaWoR: World-Space Hand Motion Reconstruction from Egocentric
  Videos}.
\newblock In \emph{Proceedings of the IEEE/CVF Conference on Computer Vision
  and Pattern Recognition (CVPR)}, pages 1805--1815, 2025.

\bibitem[Zheng et~al.(2026)Zheng, Niu, Xie, Wang, Xu, Jiang, Casta{\~n}eda, Hu,
  Tan, Fu, Darrell, Huang, Zhu, Xu, and Fan]{zheng2026egoscale}
Ruijie Zheng, Dantong Niu, Yuqi Xie, Jing Wang, Mengda Xu, Yunfan Jiang,
  Fernando Casta{\~n}eda, Fengyuan Hu, You~Liang Tan, Letian Fu, Trevor
  Darrell, Furong Huang, Yuke Zhu, Danfei Xu, and Linxi Fan.
\newblock {EgoScale: Scaling Dexterous Manipulation with Diverse Egocentric
  Human Data}.
\newblock In \emph{Conference on Robot Learning (CoRL)}, 2026.

\bibitem[Zhou et~al.(2019)Zhou, Barnes, Lu, Yang, and Li]{zhou2019continuity}
Yi Zhou, Connelly Barnes, Jingwan Lu, Jimei Yang, and Hao Li.
\newblock {On the Continuity of Rotation Representations in Neural Networks}.
\newblock In \emph{Proceedings of the IEEE/CVF Conference on Computer Vision
  and Pattern Recognition (CVPR)}, pages 5745--5753, 2019.

\bibitem[Zhu et~al.(2026)Zhu, Cai, Wang, Yang, Liu, Chen, and He]{zhu2026mint}
Zijie Zhu, Weiren Cai, Yizhou Wang, Zhenjie Yang, Yide Liu, Jiahao Chen, and
  Guanqi He.
\newblock {MINT: A Unified Model for World-Space Camera and Hand Motion
  Estimation from Scalable Egocentric Pipeline Supervision}.
\newblock \emph{arXiv preprint arXiv:2609.04958}, 2026.

\end{thebibliography}
}
\end{document}